\documentclass[11pt,twocolumn]{article}

\usepackage[T1]{fontenc}
\usepackage[utf8]{inputenc}
\usepackage{newtxtext,newtxmath}
\usepackage[a4paper,margin=1.9cm,columnsep=0.65cm]{geometry}
\usepackage{amsmath}
\usepackage{booktabs}
\usepackage{graphicx}
\usepackage{array}
\usepackage{xcolor}
\usepackage[numbers,square,sort&compress]{natbib}
\usepackage[hidelinks]{hyperref}
\usepackage{caption}
\usepackage{enumitem}
\usepackage{algorithm}
\usepackage{algpseudocode}
\setlist{nosep,leftmargin=1.2em}
\newcommand{\cnr}{\mathrm{CNR}}

\begin{document}

\twocolumn[{
\begin{center}
{\Large\bfseries A calibrated mirror contrast-to-noise ratio localizes intracranial hemorrhage on non-contrast CT
without labels or fine-tuning\par}
\vspace{0.9em}
Seda Bayat Toks\"oz$^{a,b}$ \qquad G\"ultekin I\c{s}\i k$^{a,b,*}$\\[0.5em]
\small $^{a}$Department of Computer Engineering, Faculty of Engineering, I\u{g}d\i r University, 76000
I\u{g}d\i r, T\"urkiye\\
\small $^{b}$High-Performance Computing \& Artificial Intelligence Laboratory (HIPERLAB), I\u{g}d\i r University,
76000 I\u{g}d\i r, T\"urkiye\\
\small $^{*}$Corresponding author: \href{mailto:gultekin.isik@igdir.edu.tr}{gultekin.isik@igdir.edu.tr}\\
\small ORCID: Seda Bayat Toks\"oz 0000-0002-8427-9971; G\"ultekin I\c{s}\i k 0000-0003-3037-5586
\end{center}
\vspace{0.4em}
\begin{abstract}
\noindent\textbf{Purpose.} Lesion localization on non-contrast head CT (NCCT) requires models trained on pixel or
box labels, and medical vision--language models place their boxes poorly. We tested whether the contralateral
hemisphere and the size dependence of CT noise suffice to localize and detect intracranial hemorrhage without
target-domain labels or fine-tuning.
\textbf{Methods.} Mirror-CNR proposes candidate boxes from a mirror-difference map, segments each with a frozen
MedSAM2 and keeps the candidate with the highest contrast-to-noise ratio (CNR), whose noise term is a noise--area law
fitted once without labels; the Rose criterion (CNR~$\geq$~3 or 5) sets the detection threshold. The frozen,
preregistered method was tested on the TEKNOFEST-2021 test set, the external PhysioNet CT-ICH set and
two ischemia sets.
\textbf{Results.} The noise exponents ($-$0.44, $-$0.52) were close to the $-$1/2 of uncorrelated noise. All six
hemorrhage hypotheses held: Dice was 0.764 versus 0.440 for a fixed half-brain box on TEKNOFEST and 0.361 versus 0.156
on CT-ICH, slice AUROC was 0.936 versus 0.791 and 0.783 versus 0.479, and the label-free selection matched a
label-tuned map. On CT-ICH, Dice was within 0.03--0.10 of published supervised in-domain networks, and at matched
sensitivity it was 0.538 versus 0.412 for a box-trained detector with MedSAM. On TEKNOFEST, MedGemma~2's boxes reached Dice 0.356.
In ischemia, gains required a lesion--mirror contrast of at least 7~HU.
\textbf{Conclusion.} A noise-calibrated hemispheric test localizes intracranial hemorrhage on NCCT without target
labels or fine-tuning and comes close to supervised in-domain models. Slice-level false positives and CT-invisible
ischemia remain its limits.
\end{abstract}
\vspace{0.8em}
}]

\section{Introduction}

\begin{figure*}[t]
\centering
\includegraphics[width=\textwidth]{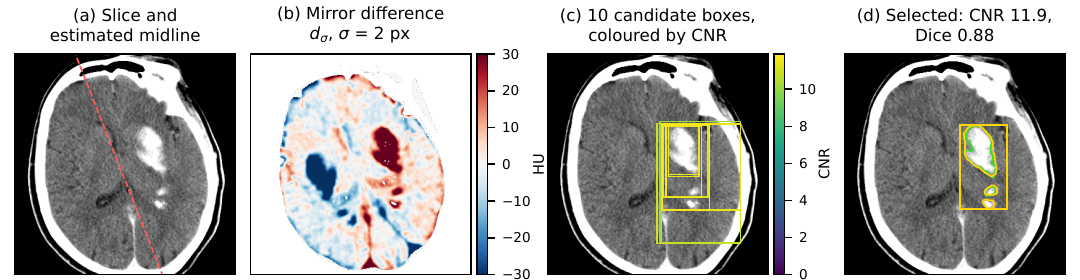}
\caption{Mirror-CNR on the TR hemorrhage slice at the median Dice. (a) Estimated midline. (b) Mirror-difference map
$d_\sigma$; the lesion appears positive and its reflection negative. (c) The largest connected component of
$\{s\,d_\sigma \geq e\}$ for each of the ten $(\sigma, e)$ settings gives a candidate box, coloured by its CNR.
(d) The frozen MedSAM2 mask of the highest-CNR candidate (yellow) and the ground truth (green). No step uses a
label.}
\label{fig:pipeline}
\end{figure*}

Non-contrast head CT (NCCT) is the first imaging test in suspected stroke, and where a hemorrhage or an early infarct
lies drives triage. Automated lesion localization on NCCT is still mostly supervised: segmentation networks are
trained on voxel masks \citep{hssayeni2020data,isik2025casaunet,toksoz2026glioma}, which require radiologist
annotation and degrade when the scanner or the population changes. Label-efficient variants reduce the annotation
burden but do not remove it. Weakly supervised methods learn from hundreds of thousands of image-level
labels \citep{rasoulian2023hgisam,ramananda2025label}, detector-based pipelines train a box detector of the YOLO
family \citep{gunduz2023yolo} to prompt the Segment Anything Model \citep{spiegler2024yolosam}, and few-shot or
meta-learning approaches still need labelled examples of the target task \citep{isik2024fewshot}.

Two recent developments promise to remove labels altogether. Promptable foundation segmenters (SAM~2, MedSAM,
MedSAM2 \citep{ravi2024sam2,ma2024medsam,ma2025medsam2}) segment a lesion well once they are given a good box, but they
do not find the lesion. Medical vision--language models (VLMs) such as MedGemma \citep{sellergren2026medgemma,
medgemma2card} are offered for localization, yet when we segmented the boxes of four open VLMs with the same MedSAM2
on hemorrhage slices from a national test set, the best model, MedGemma~2, reached a Dice of only 0.356
(Section~\ref{sec:vlm}). An independent audit has also shown that the reported medical gains of these models depend on
the evaluation protocol \citep{toksoz2026audit}. What is missing is a label-free way to find the box and to decide
whether anything is there.

Physics supplies two priors with every scan. First, the brain is approximately bilaterally symmetric, so the
contralateral hemisphere is a patient-specific reference. Net water uptake measures ischemic edema against the mirror
region \citep{minnerup2016nwu,broocks2023nwu}, and a recent automated version detects infarcts without labels but
delineates them with a Dice of only 0.47--0.48 \citep{sentker2026nwu}. Symmetry modules also improve supervised NCCT
stroke networks \citep{liang2021sean,christensen2021symmetry,shah2026asymfex}. Second, whether a region can be seen
depends on its contrast relative to the noise expected for its size. The Rose criterion states that a region is
reliably detected when its contrast-to-noise ratio (CNR) exceeds about 3--5 \citep{rose1948,burgess1999rose}. Earlier
work uses symmetry as an input to a trained network or as a measurement inside a region that is already known. To our
knowledge, no method uses a size-calibrated detectability score to decide, without labels, which candidate region to
trust and whether a lesion is present at all.

We propose \emph{Mirror-CNR}. A mirror-difference map proposes a handful of candidate boxes, a frozen MedSAM2 segments
each one, and a CNR whose noise term follows a noise--area law fitted once without labels selects among them and flags
the slice with the Rose criterion. Nothing is trained, and no label from the test domain is used. We froze the method
on development data and registered its hypotheses in a time-stamped protocol before running it on any test set.
Our contributions are:
\begin{enumerate}
\item A localization method without target labels or fine-tuning, in which a label-free noise--area law turns hemispheric asymmetry into a
size-calibrated CNR. The CNR replaces label-tuned thresholds and scales, and it supplies a physically interpretable
detection threshold.
\item A preregistered evaluation on a national test set and an external dataset from another country and clinical
setting. All six primary hemorrhage hypotheses held, and the label-free selection matched a label-tuned version.
\item A comparison with published label-efficient methods on the same external dataset under their evaluation
protocol, which we verified in their public code.
\item A visibility analysis that locates the boundary of the method in ischemia at a lesion--mirror contrast of about
7~HU, together with a head-to-head comparison with VLM boxes.
\end{enumerate}

\section{Related work}

\paragraph{Label-efficient hemorrhage segmentation on CT-ICH.} The PhysioNet CT-ICH dataset \citep{hssayeni2020data,
hssayeni2020physionet} has become a common low-data test set. Its authors reported a Dice of 0.315 for a U-Net trained
with five-fold cross-validation. \citet{rasoulian2023hgisam} trained a Swin Transformer on 752,803
RSNA slices \citep{flanders2020rsna} with image-level labels and obtained 0.444 from attention maps, against 0.438 and
0.455 for U-Net and Swin-UNETR trained on CT-ICH masks. \citet{spiegler2024yolosam} trained YOLOv8 on
4,607 box-annotated slices and prompted SAM with its boxes and points (Dice 0.629; 0.412 with MedSAM).
\citet{ramananda2025label} refined class-activation maps from RSNA image labels (0.583).
All of these learn from labels. Mirror-CNR learns nothing and uses no label from the test domain.

\paragraph{Symmetry, physics and anomaly detection.} Supervised NCCT stroke models use the contralateral side as an
extra input \citep{liang2021sean,christensen2021symmetry,shah2026asymfex}. Unsupervised alternatives reconstruct
healthy anatomy with generative models trained on normal scans \citep{walluscheck2024gan} or threshold intensity in a
known region \citep{sun2024ht}. Automated net water uptake \citep{sentker2026nwu} is the closest label-free relative,
but it measures edema rather than choosing between candidate regions. The difference in our approach is the
\emph{selector}: a CNR calibrated against an empirically fitted noise--area law, which decides between candidate
regions of very different sizes and, through the Rose criterion, decides whether to report a lesion at all.
Table~\ref{tab:approaches} summarizes what each family of methods needs and provides.

\begin{table*}[t]
\centering\small
\caption{What each family of methods needs and provides for lesion localization on NCCT. ``Target labels'':
annotations from the dataset being analysed. ``Finds the lesion'': proposes a location without a prompt.}
\label{tab:approaches}
\setlength{\tabcolsep}{5pt}
\resizebox{\textwidth}{!}{%
\begin{tabular}{@{}llllll@{}}
\toprule
Approach & Example & Labels used for training & Target labels & Finds the lesion & Decides ``lesion present''\\
\midrule
Supervised segmentation & U-Net, Swin-UNETR \citep{hssayeni2020data,rasoulian2023hgisam} & voxel masks & yes & yes & learned\\
Weak supervision & HGI-SAM, CAM refinement \citep{rasoulian2023hgisam,ramananda2025label} & image labels, other data & no$^{a}$ & yes & learned\\
Detector + promptable segmenter & YOLO + SAM \citep{spiegler2024yolosam} & boxes, other data & no & yes & detector confidence\\
Generative anomaly detection & GAN reconstruction \citep{walluscheck2024gan} & normal scans & no & residual map & tuned residual threshold\\
Automated net water uptake & \citet{sentker2026nwu} & none & no & measures a region & --\\
Promptable segmenter alone & MedSAM2 \citep{ma2025medsam2} & pretraining & no & no (needs a box) & --\\
Medical VLM & MedGemma~2 \citep{sellergren2026medgemma,medgemma2card} & pretraining & no & yes, poorly (Sec.~\ref{sec:vlm}) & free text\\
\textbf{Mirror-CNR (ours)} & -- & \textbf{none (frozen segmenter)} & \textbf{no} & \textbf{yes} & \textbf{Rose criterion (physical)}\\
\bottomrule
\multicolumn{6}{@{}l}{\footnotesize $^{a}$\citet{ramananda2025label} also train on CT-ICH folds.}
\end{tabular}}
\end{table*}

\section{Materials and methods}

\subsection{Datasets}

Table~\ref{tab:data} summarizes the data. Development used only slices from the TEKNOFEST-2021 training
release \citep{koc2022teknofest}. Testing used the competition's official test sessions (TR), the PhysioNet CT-ICH
dataset (version 1.3.1; 75 patients with traumatic brain injury scanned at 5~mm, faces blurred by the
providers) \citep{hssayeni2020data,hssayeni2020physionet,pollard2026physionet}, and two ischemia sets, AISD \citep{
liang2021sean} and CPAISD \citep{umerenkov2024cpaisd}. TEKNOFEST has no patient identifiers, so an overlap between
development and test patients cannot be excluded. This is why CT-ICH served as the external confirmation for
hemorrhage. In TR, 30 lesion slices had been used in an earlier pilot in which their brain masks and midlines were
inspected; they were excluded from the primary analysis, leaving 70 hemorrhage and 65 ischemia slices, and all
slices were analysed as a sensitivity check. The AISD and CPAISD slices had been sampled for an earlier evaluation of
VLM localization, before this method existed, and the method had never been run on them.

For CT-ICH, the preparation rule was fixed in a separate commit before any method run. Slices were read from NIfTI in
HU. A lesion slice had a mask component of at least 30 pixels after merging components closer than 8 pixels. A normal
slice had an empty mask and a brain mask of at least 2,000 pixels; at most ten normal slices were drawn per patient
with a fixed seed. One lesion slice was excluded because its brain mask was below 2,000 pixels, leaving 317.
Only public, de-identified datasets were used, so no new ethics approval was required; the CT-ICH collection was
approved by its providers' ethics board \citep{hssayeni2020data}.

\begin{table*}[t]
\centering\small
\caption{Data. Lesion type is given as input, as in a prompted query, and normal slices are scored with each type's
sign. ``CI unit'': unit resampled in the bootstrap. hem.: hemorrhage; isch.: ischemia.}
\label{tab:data}
\setlength{\tabcolsep}{5pt}
\resizebox{\textwidth}{!}{%
\begin{tabular}{@{}lllll@{}}
\toprule
Set & Role & Lesion slices & Normal slices & CI unit\\
\midrule
TEKNOFEST-2021 training, D0--D2 \citep{koc2022teknofest} & design; noise law on D0+D1 without labels & 390 hem., 390 isch. & 370 & --\\
TEKNOFEST-2021 official test (TR) \citep{koc2022teknofest} & test; hemorrhage primary, ischemia secondary & 84 hem. (70 primary), 81 isch. (65 primary) & 130 & slice\\
CT-ICH 1.3.1, Iraq, trauma, 5 mm \citep{hssayeni2020data,hssayeni2020physionet} & external test; hemorrhage primary & 317 (36 patients) & 736 (75 patients) & patient\\
AISD \citep{liang2021sean} & external test; ischemia secondary & 300 (300 patients) & -- & patient\\
CPAISD \citep{umerenkov2024cpaisd} & external test; ischemia secondary & 250 (85 studies) & -- & study\\
\bottomrule
\end{tabular}}
\end{table*}

\subsection{Mirror-CNR}

Figure~\ref{fig:pipeline} illustrates the steps. Let $I$ be a slice in HU and $s=+1$ for hemorrhage and $s=-1$ for
ischemia.

\paragraph{Brain mask and midline.} The head is the largest connected region with $I>-300$~HU. The skull is the
largest bone component ($I>300$~HU) together with bone fragments inside its convex hull. The brain mask $B$ is the
skull's convex hull minus dilated bone, restricted to $-20\leq I\leq 100$~HU. The midline $\ell$ is the line that
maximizes the overlap between $B$ and its reflection, searched over $\pm$40 pixels and $\pm$30$^\circ$ from coarse to
fine. $R_\ell$ denotes reflection about $\ell$.

\paragraph{Candidates.} On the parenchyma $P=B\cap\{15\leq I\leq 100\}$, a normalized Gaussian smoothing
$S_\sigma = G_\sigma*(I\,\mathbf{1}_P)\,/\,G_\sigma*\mathbf{1}_P$ (defined where the denominator exceeds 0.3) gives the
mirror difference $d_\sigma = S_\sigma - R_\ell(S_\sigma)$. For $\sigma\in\{2,4\}$ pixels and thresholds
$e\in\{2,4,6,10,15\}$~HU, the candidate is the largest connected component of $B\cap\{s\,d_\sigma\geq e\}$ with at
least 30 pixels. These ten settings span the expected contrasts, from a few HU for ischemic edema to tens of HU for
acute blood. No setting is chosen; all candidates are kept.

\paragraph{Frozen segmenter.} Each candidate's bounding box prompts MedSAM2 \citep{ma2025medsam2} (checkpoint
\texttt{MedSAM2\_latest}, SAM2.1 Hiera-Tiny at 512 pixels, 2D image predictor, single box, brain window 40/80~HU
replicated to three channels). Mirror-CNR needs at most ten prompts per slice. The
resulting mask $M$ is used both as the candidate's output and to measure its evidence.

\paragraph{Size-calibrated CNR.} Let $K=M\cap B\cap\{I\leq 100\}$ with $n=|K|$ pixels (the upper bound excludes
calcification). The ring contrast is $c_1 = \operatorname{med}_K I - \operatorname{med}_{\mathcal R} I$, where
$\mathcal R$ is the 3--5~mm ring around $M$ inside $P$, and the mirror contrast is
$c_2 = \operatorname{med}_K I - \operatorname{med}_{R_\ell(M)\cap B\cap\{I\leq 100\}} I$. Then
\begin{equation}
\cnr = \min\!\left(\frac{s\,c_1}{\tau_1(n)},\ \frac{s\,c_2}{\tau_2(n)}\right),\qquad \tau_k(n)=a_k\,n^{\beta_k},
\label{eq:cnr}
\end{equation}
and $\cnr$ is undefined for $n<30$. The minimum requires a lesion to stand out from both its surroundings and its
mirror image. This rejects symmetric structures such as the ventricles and asymmetries without local contrast, such
as a tilted head. The denominators encode the fact that a median over a small region is noisy and a median over a large
region is not. Without them, a few-pixel region with a large contrast always beats a large region with a small but
reliable one.

\paragraph{Noise--area law.} $\tau_k(n)$ was fitted once, before any test run, on 550 development slices (D0+D1),
using every candidate mask of an exhaustive grid search (107,803 candidates with $n\geq 30$). Lesion labels were not
used, and neither was the information of which slices contained a lesion. In 12 equal-count bins of $\log n$, the
robust spread (median absolute deviation $\times$1.4826) of the raw contrasts $c_k$ was computed, and $\log\tau$ was
regressed on $\log n$. The spread across all candidates of all slices is dominated by background anatomy and noise,
because lesions are rare among the candidates.

\paragraph{Selection and detection.} Mirror-CNR outputs the mask of the candidate with the highest CNR. The slice score
is that CNR. A slice is reported as positive when $\cnr\geq k$, with $k=3$ or $k=5$ taken from the Rose
criterion \citep{rose1948,burgess1999rose} and not tuned. Algorithm~\ref{alg:mirror} lists the procedure.

\begin{algorithm}[t]
\caption{Mirror-CNR for one slice}\label{alg:mirror}
\small
\begin{algorithmic}[1]
\Require slice $I$ (HU), lesion sign $s$, frozen MedSAM2, noise law $\tau_{1,2}(n)$ fitted without labels
\State $B \gets$ brain mask$(I)$; \textbf{if} $|B| < 2000$ \textbf{return} no finding
\State $\ell \gets$ midline$(B)$; $P \gets B\cap\{15\le I\le 100\}$
\State $\mathcal{C}\gets\emptyset$
\For{$\sigma \in \{2,4\}$}
  \State $d_\sigma \gets S_\sigma - R_\ell(S_\sigma)$ \Comment{normalized smoothing on $P$}
  \For{$e \in \{2,4,6,10,15\}$ HU}
    \State $C \gets$ largest component of $B\cap\{s\,d_\sigma\ge e\}$; skip if $|C|<30$
    \State $M \gets \mathrm{MedSAM2}(I, \mathrm{bbox}(C))$
    \State add $(M, \cnr(M))$ to $\mathcal{C}$ \Comment{Eq.~(\ref{eq:cnr})}
  \EndFor
\EndFor
\State $(M^\ast, c^\ast) \gets \arg\max_{\mathcal{C}} \cnr$
\State \Return mask $M^\ast$, score $c^\ast$, finding $= [c^\ast \ge k]$, $k\in\{3,5\}$
\end{algorithmic}
\end{algorithm}

\subsection{Development, freezing and preregistration}

All design work used TEKNOFEST training slices, split into D0 (100 slices), D1 (450) and D2 (600), with labels used
only to evaluate design variants. Two earlier designs were tested under their own protocols and are reported here
because they shaped the final method. A hemisphere-paired search, which compared the best candidate of each
hemisphere, failed both of its primary criteria on D0+D1. A grid search with the CNR of Eq.~(\ref{eq:cnr}) and a
multiplicity penalty improved hemorrhage Dice over the fixed half-brain box on D2 (0.502 versus 0.335) but lost on
ischemia (0.260 versus 0.343). Letting the mirror map propose the candidates and the CNR select among them gave
0.567 (hemorrhage) and 0.387 (ischemia) on D2, and this version was frozen. The noise law, the method, the comparators
and the decision rules were committed to a version-controlled protocol before any test set was touched. Every
analysis that was not preregistered is labelled as such below.

\subsection{Comparators}

All comparators use the same MedSAM2 and the same metrics.
\emph{Fixed half-brain box}: the fixed-scale search of our earlier pipeline, a 3$\times$3 grid of boxes half the size
of the brain's bounding box at half-box steps, ranked by a hand-crafted label-free HU score (ring and mirror contrast,
fill ratio and prompt stability); its score is that HU score.
\emph{Label-tuned asymmetry map}: the same mirror-difference map with the single $(\sigma,e)$ that maximized Dice on the
390 labelled development slices of each type (hemorrhage $\sigma=2$, 15~HU; ischemia $\sigma=4$, 4~HU); its score is the
component area. This comparator asks whether the label-free CNR selection can replace label tuning.
\emph{HU window} (hemorrhage only): the brain restricted to 50--90~HU after a 3$\times$3 median filter and an opening,
with the window chosen with labels on development data.
\emph{Grid CNR search}: our earlier grid version (204 boxes at four scales).
\emph{Whole-brain box}, and the \emph{ground-truth box} as a labelled ceiling.
\emph{VLM boxes} (TR only, descriptive): MedGemma~2 E4B, Gemma~4 E4B, MedGemma~1.5 4B and Qwen3.5-9B with a location
prompt, eight samples per slice, each box segmented by MedSAM2, with empty or unparseable answers counted as Dice 0.

\subsection{Outcomes and statistics}\label{sec:stats}

The primary outcome is the 2D Dice between the MedSAM2 mask of the selected box and the reference mask, averaged over
lesion slices. Detection is measured by the AUROC of the slice score between lesion and normal slices and by
sensitivity and specificity at $\cnr\geq 3$ and $\geq 5$. For hemorrhage, each dataset had three primary hypotheses:
\textbf{H1}, Dice(Mirror-CNR) $-$ Dice(fixed box) $\geq +0.05$ and significant; \textbf{H2}, non-inferiority to the
label-tuned map (lower 95\% confidence bound of the Dice difference above $-0.05$); and \textbf{H3}, AUROC(Mirror-CNR)
$-$ AUROC(fixed box) $\geq +0.05$ and significant. H1 and H3 were Holm-adjusted within each dataset (two-sided
$\alpha=0.05$). Confidence intervals use 2,000 bootstrap resamples (seed 2026), resampling slices in TR, which has no
patient identifiers, and patients or studies elsewhere. Ischemia outcomes were secondary and had no decision rule; they
were stratified by the lesion--mirror contrast measured from the reference mask (below 3, 3--7 and at least 7~HU,
signed by lesion type). Preregistered CT-ICH secondary outcomes were the patient-level AUROC of the highest slice
score, the 3D Dice obtained by keeping masks only on slices with $\cnr\geq 5$, and Dice by hemorrhage subtype.

\paragraph{Protocol-matched literature comparison (not preregistered).} To compare with published CT-ICH results, we
re-scored the preregistered all-slice CT-ICH run under the protocol of \citet{rasoulian2023hgisam},
which we verified in their public code. Their Dice is computed on every slice with a reference mask, and their
detection ``AUC'' is computed from 0/1 predictions and therefore equals the mean of sensitivity and specificity at one
threshold. \citet{spiegler2024yolosam} do not state their protocol, but their mean Dice (0.629) exceeds
their slice sensitivity (0.626), which is possible only if missed slices are excluded. We therefore also report Dice on
the slices that Mirror-CNR detects. The 606 slices on which the method does not run (brain mask below 2,000 pixels)
count as negative, and no threshold was tuned.

\subsection{Software}

Analyses used Python with NumPy, SciPy and Matplotlib, and the public MedSAM2 code and checkpoint \citep{ma2025medsam2}
on a single consumer GPU (NVIDIA GeForce RTX 5090; Blackwell architecture, 21,760 CUDA cores, 32~GB GDDR7 memory). An AI assistant (Claude, Anthropic) was used as an aid in coding, and for review and
language editing; the idea, the experimental design and the writing are the authors' own.

\section{Results}

\subsection{The noise--area law follows uncorrelated noise}

\begin{figure}[t]
\centering
\includegraphics[width=\columnwidth]{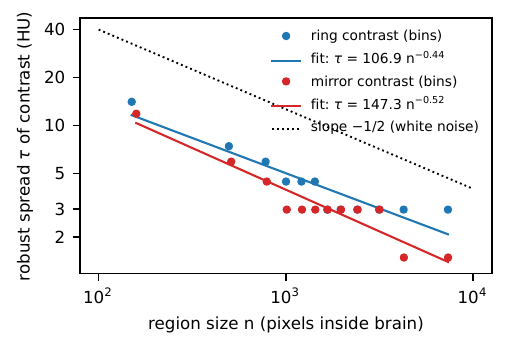}
\caption{Noise--area law fitted without labels on 107,803 development candidates. The robust spread of the contrast
falls as $n^{-0.44}$ (ring) and $n^{-0.52}$ (mirror), close to the $n^{-1/2}$ expected for uncorrelated pixel noise
(dotted). The steps come from medians of integer HU values.}
\label{fig:noise}
\end{figure}

The fitted laws were $\tau_1(n)=106.9\,n^{-0.443}$~HU for the ring contrast and $\tau_2(n)=147.3\,n^{-0.524}$~HU for
the mirror contrast (Figure~\ref{fig:noise}). A 100-pixel region therefore needs a contrast of about 13--14~HU to reach
a CNR of 1, whereas a 10,000-pixel region needs 1.2--1.8~HU. Both exponents are close to the $-1/2$ of averaging
uncorrelated pixel noise. This makes the CNR a physically meaningful quantity rather than an arbitrary score, so a
threshold taken from the Rose criterion is meaningful as well.

\subsection{Hemorrhage: all preregistered hypotheses held}

\begin{table*}[t]
\centering\small
\caption{Main results (Dice of the MedSAM2 mask of the selected box; AUROC of the slice score against normal slices).
TR results exclude the 30 pilot slices. Differences are given with 95\% bootstrap confidence intervals (slice-level in
TR, patient- or study-clustered elsewhere). Rows in italics use labels.}
\label{tab:main}
\setlength{\tabcolsep}{3pt}
\resizebox{\textwidth}{!}{%
\begin{tabular}{@{}lccccccc@{}}
\toprule
& \multicolumn{2}{c}{TR hemorrhage (70)} & \multicolumn{2}{c}{CT-ICH hemorrhage (317)} & TR ischemia (65) &
AISD (300) & CPAISD (250)\\
\cmidrule(lr){2-3}\cmidrule(lr){4-5}
Arm & Dice & AUROC & Dice & AUROC & Dice & Dice & Dice\\
\midrule
\textbf{Mirror-CNR (ours)} & \textbf{0.764} & \textbf{0.936} & \textbf{0.361} & \textbf{0.783} & 0.402 & 0.159 &
0.104\\
Fixed half-brain box & 0.440 & 0.791 & 0.156 & 0.479 & 0.340 & 0.155 & 0.225\\
\textit{Label-tuned asymmetry map} & 0.725 & 0.918 & 0.331 & 0.738 & 0.430 & 0.167 & 0.171\\
\textit{HU window 50--90 HU} & 0.610 & 0.833 & 0.361 & 0.570 & -- & -- & --\\
Grid CNR search & 0.629 & 0.872 & 0.283 & 0.698 & 0.309 & 0.136 & 0.077\\
Whole-brain box & 0.176 & -- & 0.157 & -- & 0.158 & 0.076 & 0.156\\
\textit{Ground-truth box (ceiling)} & 0.925 & -- & 0.765 & -- & 0.828 & 0.802 & 0.729\\
\midrule
Ours $-$ fixed box & +0.324 & +0.145 & +0.204 & +0.304 & +0.061 & +0.004 & $-$0.121\\
& [+0.242, +0.410] & [+0.075, +0.217] & [+0.133, +0.268] & [+0.219, +0.378] & [$-$0.008, +0.130] &
[$-$0.017, +0.027] & [$-$0.166, $-$0.074]\\
Ours $-$ label-tuned map & +0.039 & & +0.030 & & $-$0.028 & $-$0.008 & $-$0.067\\
& [+0.009, +0.074] & & [+0.007, +0.053] & & [$-$0.083, +0.024] & [$-$0.025, +0.009] & [$-$0.096, $-$0.037]\\
\bottomrule
\end{tabular}}
\end{table*}

Table~\ref{tab:main} gives the main results. On TR, Mirror-CNR reached a Dice of 0.764 against 0.440 for the fixed
half-brain box (H1: +0.324, 95\% CI +0.242 to +0.410, Holm-significant), was not inferior to the label-tuned map
(H2: +0.039, +0.009 to +0.074) and separated hemorrhage from normal slices better (H3: AUROC 0.936 versus 0.791,
+0.145, +0.075 to +0.217). Including the 30 pilot slices gave 0.746 versus 0.417. The selected box's centre lay inside
the reference box in 86\% of slices.

On the external CT-ICH set, all three hypotheses held again: Dice 0.361 versus 0.156 (+0.204, +0.133 to +0.268), +0.030
(+0.007 to +0.053) against the label-tuned map, and AUROC 0.783 versus 0.479 (+0.304, +0.219 to +0.378). In both
datasets the confidence interval of H2 also excluded zero, so the label-free selection did slightly better than the
label-tuned threshold. Non-inferiority was the preregistered claim, so we report the superiority as descriptive. The
HU window matched Mirror-CNR's Dice on CT-ICH (0.361) but not its detection (AUROC 0.570), and it was clearly worse on
TR (0.610).

Absolute Dice was lower on CT-ICH than on TR, and so was the labelled ceiling (0.765 versus 0.925). CT-ICH lesions are
smaller per slice, and many slices contain only a thin rim of blood. Where the lesion was visible against its mirror
(at least 7~HU, 233 slices), Mirror-CNR reached 0.483 against 0.204 for the fixed box; below 3~HU (34 slices) it
returned nothing useful (0.000 versus 0.019). At $\cnr\geq 3$, sensitivity and specificity were 0.87 and 0.83 on TR and
0.61 and 0.81 on CT-ICH. At $\cnr\geq 5$ they were 0.63 and 1.00, and 0.33 and 0.96.

\subsection{Comparison with published methods on CT-ICH}

\begin{table*}[t]
\centering\small
\caption{CT-ICH, same 75 patients: Mirror-CNR against published label-efficient and supervised methods. Published
values are taken from the cited papers; where two papers report the same baseline, both values are given. P1: Dice on
every slice with a reference mask (protocol verified in the public code of Rasoulian et al.). P2: Dice on detected
slices only (inferred for Spiegler et al., see Section~\ref{sec:stats}). ``AUC'': mean of slice sensitivity and
specificity at one operating point, as computed by Rasoulian et al.}
\label{tab:lit}
\setlength{\tabcolsep}{4pt}
\resizebox{\textwidth}{!}{%
\begin{tabular}{@{}llcccc@{}}
\toprule
Method & Labels used for training & Trained on CT-ICH & Dice & Protocol & ``AUC''\\
\midrule
U-Net, five-fold CV \citep{hssayeni2020data} & CT-ICH voxel masks & yes & 0.315 & unclear & --\\
U-Net, five-fold CV \citep{rasoulian2023hgisam,spiegler2024yolosam} & CT-ICH voxel masks & yes & 0.438 / 0.388 & P1 & 0.770 / 0.757\\
Swin-UNETR, five-fold CV \citep{rasoulian2023hgisam,spiegler2024yolosam} & CT-ICH voxel masks & yes & 0.455 / 0.428 & P1 & 0.793 / 0.764\\
Swin-Grad-CAM \citep{rasoulian2023hgisam} & 752,803 RSNA image labels & no & 0.237 & P1 & --\\
HGI-SAM \citep{rasoulian2023hgisam,spiegler2024yolosam} & 752,803 RSNA image labels & no & 0.444 / 0.403 & P1 & 0.891 / 0.880\\
\citet{ramananda2025label} & RSNA image labels, CT-ICH folds & yes & 0.583 & not stated & --\\
YOLO box + MedSAM \citep{spiegler2024yolosam} & 5,543 boxes on 4,607 slices & no & 0.412 & P2 & 0.796\\
YOLO box + SAM \citep{spiegler2024yolosam} & 5,543 boxes & no & 0.562 & P2 & 0.796\\
YOLO box and points + SAM \citep{spiegler2024yolosam} & 5,543 boxes & no & 0.629 & P2 & 0.796\\
\midrule
\textbf{Mirror-CNR (ours)} & \textbf{none} & \textbf{no} & \textbf{0.360} & P1 & \textbf{0.736} ($k=3$)\\
\textbf{Mirror-CNR (ours)}, $\cnr\geq 3$ & \textbf{none} & \textbf{no} & \textbf{0.538} & P2 & \\
\bottomrule
\end{tabular}}
\end{table*}

Table~\ref{tab:lit} places Mirror-CNR among published results on the same patients. Under the verified protocol (P1,
318 slices), its Dice was 0.360 (standard error 0.021). This exceeds the U-Net of the dataset's authors and the
Grad-CAM baseline and lies 0.03--0.10 below U-Net and Swin-UNETR trained on CT-ICH masks and HGI-SAM. All of these use
labels. Under the inferred protocol of Spiegler et al. (P2), the matched operating point is $\cnr\geq 3$, where the
slice sensitivity (0.607) is close to that of their detector (0.626). There, Mirror-CNR's Dice on the 193 detected
slices was 0.538 [0.402, 0.628], above YOLO + MedSAM (0.412) and close to YOLO + SAM with a box prompt (0.562). Detection
is where Mirror-CNR falls behind. Over all 2,814 slices, the mean of sensitivity and specificity was 0.736 [0.669,
0.793] at $k=3$ (precision 0.363), against 0.770 for a U-Net, 0.796 for YOLO and 0.891 for HGI-SAM.

\subsection{Patient level, volume and subtypes on CT-ICH}

The patient-level AUROC of the highest slice score was 0.712 [0.589, 0.822] (36 hemorrhage, 39 non-hemorrhage
patients). At $\cnr\geq 3$, 35 of the 36 hemorrhage patients had at least one detected slice, matching the
patient-level recall reported for YOLO (34 of 35) \citep{spiegler2024yolosam}. However, 38 of the 39 non-hemorrhage
patients also had one. At $\cnr\geq 5$, 21 of the 39 (54\%) did. With about 37 slices per patient, a slice-level
threshold accumulates false positives at the patient level. The 3D Dice was correspondingly low (mean 0.210, median 0;
10 of 36 patients at least 0.3, maximum 0.837). By subtype, Mirror-CNR was best on subdural (0.572; 56 slices, 4
patients) and epidural hemorrhage (0.395; 173 slices, 21 patients), followed by intraventricular (0.225) and
intraparenchymal (0.217), and worst on subarachnoid hemorrhage (0.108; 18 slices). It exceeded the fixed box in every
subtype. We had preregistered the concern that skull-adjacent bleeds would defeat the brain mask and the ring
contrast; it did not materialize. Table~\ref{tab:sub} lists the subtype results.

\begin{table}[t]
\centering\small
\caption{CT-ICH by hemorrhage subtype (preregistered secondary, descriptive). A slice can carry several subtypes.
Differences are patient-clustered.}
\label{tab:sub}
\setlength{\tabcolsep}{3pt}
\resizebox{\columnwidth}{!}{%
\begin{tabular}{@{}lcccc@{}}
\toprule
Subtype & Slices (patients) & Mirror-CNR & Fixed box & Difference [95\% CI]\\
\midrule
Subdural & 56 (4) & 0.572 & 0.251 & +0.321 [+0.211, +0.400]\\
Epidural & 173 (21) & 0.395 & 0.184 & +0.211 [+0.127, +0.293]\\
Intraventricular & 24 (5) & 0.225 & 0.097 & +0.128 [$-$0.111, +0.424]\\
Intraparenchymal & 72 (16) & 0.217 & 0.060 & +0.157 [+0.044, +0.295]\\
Subarachnoid & 18 (7) & 0.108 & 0.055 & +0.053 [$-$0.011, +0.155]\\
\bottomrule
\end{tabular}}
\end{table}

\subsection{VLM boxes}\label{sec:vlm}

On the same 70 TR hemorrhage slices and with the same MedSAM2, the boxes of four VLMs gave mean Dice values of 0.356
(MedGemma~2 E4B), 0.278 (Gemma~4 E4B), 0.244 (Qwen3.5-9B) and 0.184 (MedGemma~1.5 4B), averaged over eight samples.
Mirror-CNR exceeded MedGemma~2 by +0.408 [+0.335, +0.479] without any model in the loop.

\subsection{Ischemia: a visibility boundary}

\begin{figure*}[t]
\centering
\includegraphics[width=\textwidth]{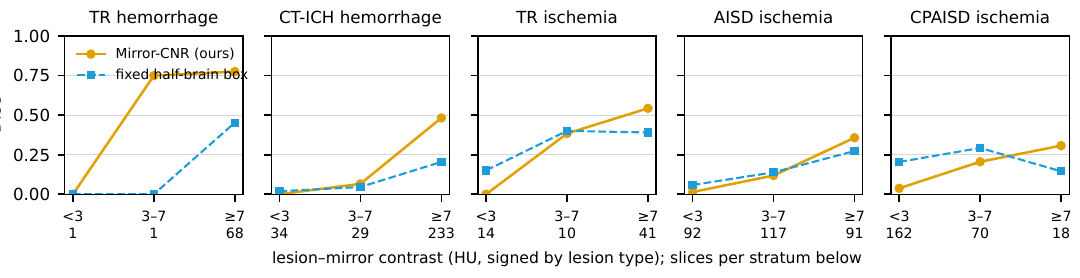}
\caption{Dice by lesion--mirror contrast measured from the reference mask (signed by lesion type). Mirror-CNR exceeds
the fixed half-brain box wherever the lesion differs from its mirror by at least 7~HU, in all five test sets, and falls
below it when the lesion is not visible on NCCT (below 3~HU). The share of invisible ischemic slices explains the
dataset-level differences in Table~\ref{tab:main}. Twenty-one CT-ICH slices without a defined mirror contrast are not
shown.}
\label{fig:vis}
\end{figure*}

Pooled over all slices, ischemia results differed by dataset: +0.061 on TR (not significant), +0.004 on AISD and
$-$0.121 on CPAISD against the fixed box (Table~\ref{tab:main}). The visibility strata explain the difference
(Figure~\ref{fig:vis}). In every dataset, Mirror-CNR exceeded the fixed box when the lesion--mirror contrast was at
least 7~HU (TR +0.153, 41 slices; AISD +0.084, 91; CPAISD +0.162, 18) and fell below it when the contrast was under
3~HU. In CPAISD, 65\% of the slices (162 of 250) were in that invisible stratum. When nothing is visible, a large fixed
box placed on the brain still overlaps the lesion by chance, whereas a method that looks for evidence finds none. On
TR, the ischemia AUROC was 0.759 for Mirror-CNR and 0.737 for the fixed box.

\subsection{Examples}

\begin{figure*}[t]
\centering
\includegraphics[width=\textwidth]{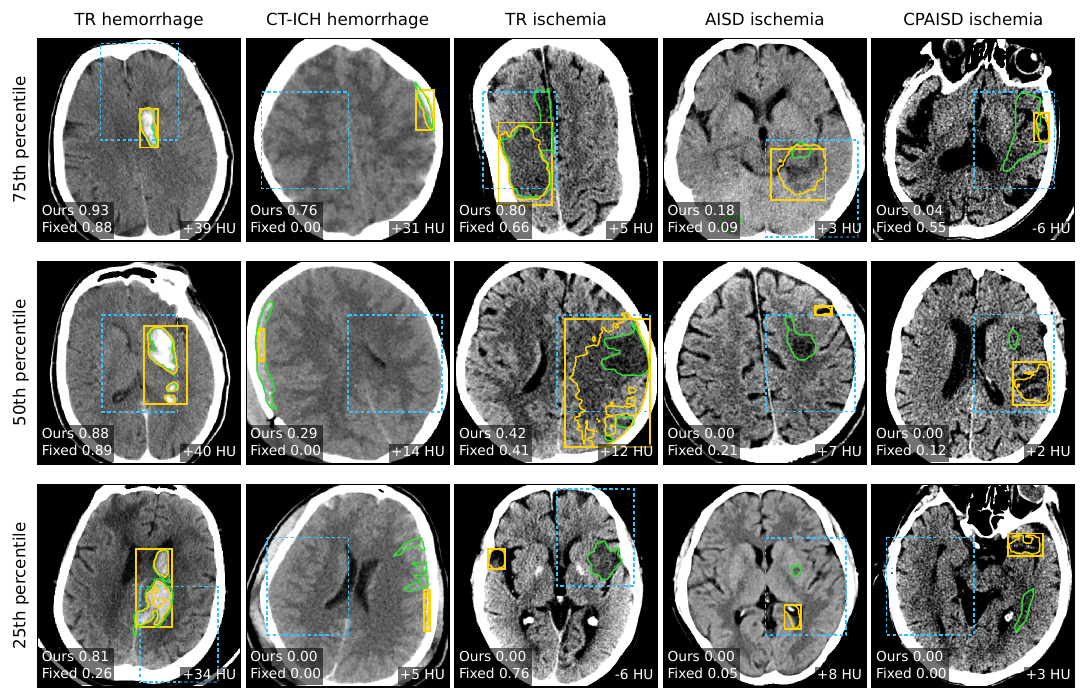}
\caption{Examples from all five test sets, chosen by a fixed rule: the slices at the 75th, 50th and 25th percentile
of Mirror-CNR Dice in each set. Green: reference mask. Yellow: Mirror-CNR box and its MedSAM2 mask. Dashed blue: fixed
half-brain box. Bottom left: Dice of both; bottom right: lesion--mirror contrast. Hemorrhage is shown with a 40/80~HU
window and ischemia with 35/40~HU (display only). The lower rows show the failure modes: thin extra-axial blood with
low contrast (CT-ICH) and ischemia that is barely visible on NCCT.}
\label{fig:examples}
\end{figure*}

Figure~\ref{fig:examples} shows slices at fixed Dice percentiles of every test set. These are not selected cases. In
hemorrhage, Mirror-CNR's boxes are tight around the blood, while the fixed box often covers a whole quadrant. The
CT-ICH failures are thin extra-axial collections with little contrast. In ischemia, Mirror-CNR finds visible
hypodensities and fails where the reference lesion is barely different from its mirror, which is the visibility
boundary of Figure~\ref{fig:vis}.

\section{Discussion}

A label-free noise--area law, the patient's own mirror image and a frozen promptable segmenter were enough to localize
intracranial hemorrhage on NCCT. The results held under preregistered rules on a national test set and on an external
trauma cohort from another country, and on that cohort Dice came within 0.03--0.10 of networks trained on its own masks.

\paragraph{Why it works.} The method rests on two physical facts. The contralateral hemisphere predicts what the
parenchyma should look like in a given patient, slice and scanner, so the comparison needs no population model. The
noise of a regional median falls with region size roughly as $n^{-1/2}$ (Figure~\ref{fig:noise}), so contrast must be
judged relative to size. Earlier hand-crafted scores ignored this and favoured tiny regions with spuriously large
contrast. Dividing by $\tau(n)$ turns contrast into detectability and lets a single number choose between candidates
of very different sizes, which is the role that label-tuned thresholds play elsewhere. The finding that label-free
selection matched, and slightly exceeded, a threshold tuned with labels on 390 development lesions of each type supports this
interpretation. The minimum over ring and mirror contrast, in turn, suppresses symmetric anatomy and global
asymmetries.

\paragraph{What is new relative to the literature.} Weakly supervised and detector-based methods on CT-ICH use
between thousands of boxes and hundreds of thousands of image labels from other datasets, and the supervised baselines
are trained on CT-ICH itself \citep{hssayeni2020data,rasoulian2023hgisam,spiegler2024yolosam,ramananda2025label}.
Mirror-CNR uses no label from the test domain and trains nothing. In machine-learning terms it is a zero-shot transfer
of a physics rule, not a few-shot method. Its competitive Dice therefore says something about the problem itself:
much of hemorrhage localization on NCCT is a detectability question that physics can answer. The detection results
show the other side. Trained classifiers separate hemorrhage from normal slices better (Table~\ref{tab:lit}), because
they learn which asymmetries are benign, whereas a physical criterion flags every asymmetry that is detectable.

\paragraph{A label-free verifier for VLMs.} The CNR is computed from the image alone, for any proposed box. It can
therefore check the box of a VLM, a detector or a human, and it can reject a proposal that has no physical support.
VLM boxes were far worse than Mirror-CNR on the same slices (Section~\ref{sec:vlm}), which suggests that such a check
is needed before VLM localization is used. Because the score is interpretable in HU and in Rose units, a disagreement
between a model and the physics can be shown to a reader.

\paragraph{Limitations.} First, the method is two-dimensional and slice-based. At the patient level, a slice threshold
of $\cnr\geq 3$ or 5 produced false alarms in most non-hemorrhage patients, and a calibrated patient-level rule is
still to be developed. Second, the midline is estimated from the symmetry of the brain mask alone. Estimated tilts
above 15$^\circ$ occurred in 16--23\% of slices, depending on the dataset, and were not checked against a manual
midline. Mass effect and midline shift also violate the symmetry assumption. Third, the design was chosen on labelled
development slices from TEKNOFEST, so the method is free of test-domain labels, not of all labels. Fourth, MedSAM2 is
frozen but was trained with labels. The published MedSAM data list includes another intracranial hemorrhage CT
dataset, although not CT-ICH, and we could not inspect MedSAM2's own list. Fifth, ischemia that is invisible on NCCT
is outside the reach of any intensity-based method. In TEKNOFEST, head CT and diffusion MRI were examined together
when ischemic strokes were annotated, especially hyperacute ones \citep{koc2022teknofest}, so some reference lesions
are expected to be invisible on CT. Sixth, CT-ICH is
a single-centre trauma cohort with 5~mm slices, and subdural hemorrhage was represented by only four patients.
Finally, the literature comparison was not preregistered, and the protocol of one comparator had to be inferred.

\paragraph{Future work.} Natural next steps are a patient-level decision with multiplicity correction across slices, a
3D extension that pools evidence over adjacent slices, and the use of the CNR as a verifier or reward for VLM
localization.

\section{Conclusion}

A contrast-to-noise ratio calibrated with a label-free noise--area law turns the patient's own mirror image into a
selector for a frozen segmenter. Without target labels or fine-tuning, it localized intracranial hemorrhage on NCCT in a
national test set and an external trauma cohort under preregistered rules, matched a label-tuned version and came
close to supervised in-domain networks. Its limits are slice-level false positives and ischemia that NCCT does not
show.

\section*{Statements and Declarations}

\paragraph{Data availability.} TEKNOFEST-2021 is distributed through the open data portal of the Turkish Ministry of
Health under its attribution licence \citep{koc2022teknofest}. CT-ICH is available on PhysioNet under the PhysioNet Restricted Health Data Licence
1.5.0 \citep{hssayeni2020physionet}. AISD \citep{liang2021sean} and CPAISD \citep{umerenkov2024cpaisd} are public. No
image data were redistributed. The per-slice results on TEKNOFEST-2021, AISD and CPAISD are archived with the code. For
CT-ICH, whose labels may not be redistributed, only the per-slice Mirror-CNR scores are shared, together with a script
that recomputes the reported CT-ICH metrics from a licensed copy of the data.

\paragraph{Code availability.} The code, the frozen noise--area law, the raw contrasts it was fitted on and the
per-slice results are archived on Zenodo \citep{bayattoksoz2026mirrorcnr}, \url{https://doi.org/10.5281/zenodo.25151912},
and maintained at \url{https://github.com/tekinonlayn/mirror-cnr}, as required by the CT-ICH data use agreement; no image data are
included. The time-stamped protocol is available from the authors on request.

\paragraph{Competing interests.} The authors declare no competing interests.

\paragraph{Ethics approval and consent.} Only public, de-identified datasets were used, so no new ethics approval or
consent to participate was required; the CT-ICH collection was approved by its providers' ethics board
\citep{hssayeni2020data}. Consent for publication: not applicable.

\paragraph{Funding.} This work was supported by the Scientific and Technological Research Council of T\"urkiye
(T\"UB\.{I}TAK) under the 3501 Career Development Program, grant number 125E601. The funder had no role in study
design, data analysis, the decision to publish or the preparation of the manuscript.

\paragraph{Author contributions.} G\"ultekin I\c{s}\i k: Conceptualization, Methodology, Supervision, Writing --
original draft, Writing -- review \& editing. Seda Bayat Toks\"oz: Methodology, Validation, Writing -- review \&
editing. Both authors read and approved the final manuscript.

\paragraph{Declaration of generative AI and AI-assisted technologies in the manuscript preparation process.} The
idea, the experimental design and the writing are the authors' own. An AI assistant (Claude, Anthropic) was used as an
aid in coding, and for review and language editing. The authors take full responsibility for the content.

\paragraph{Acknowledgements.} We thank the providers of the TEKNOFEST-2021, CT-ICH, AISD and CPAISD datasets for making
them available.

\small
\bibliographystyle{unsrtnat}
\bibliography{refs}

\end{document}